\documentclass{article}

\usepackage[dblblindworkshop, final]{neurips_2026}
\workshoptitle{UniReps: Unifying Representations in Neural Models}   %

\usepackage[utf8]{inputenc} %
\usepackage[T1]{fontenc}    %
\usepackage{hyperref}       %
\usepackage{url}            %
\usepackage{booktabs}       %
\usepackage{amsfonts}       %
\usepackage{nicefrac}       %
\usepackage{microtype}      %
\usepackage{amsmath}
\usepackage{graphicx}
\usepackage{amsmath,amssymb}
\usepackage{bm} %

\title{Sparse Scene Encoding with Foveated View Set Transformers}

\author{%
  Emmanuel Daucé \\
  Institut de Neurosciences de la Timone\\
  Centrale Mediterranée\\
  Marseille, France \\
  \texttt{emmanuel.dauce@centrale-med.fr} \\
  \And
  Laurent U Perrinet \\
  Institut de Neurosciences de la Timone\\
  CNRS, Aix-Marseille Univ\\
  Marseille, France \\
  \texttt{laurent.perrinet@univ-amu.fr}
}

\begin{document}

\maketitle

\begin{abstract}
  Standard self-supervised visual encoders produce global feature vectors that are rich in semantics but largely devoid of spatial content: shifted views of the same scene are trained to yield near-identical representations, erasing the very information needed to recover their relative position. This paper studies self-supervised representations learned from foveated visual inputs, where high resolution is restricted to the center of each view. We show that combining a forward model, predicting the representation of a target view from the current view and a motor command, with an inverse model, recovering that command from a pair of representations, is enough to force latent representations to re-integrate spatial content. The resulting description is equivariant rather than invariant, without requiring any explicit geometric constraint on the embedding space. Crucially, this spatial content can be inserted into a pretrained encoder through fine-tuning alone, while label information is largely preserved throughout the procedure. This spatial content supports powerful predictive mechanisms: a target feature vector, or ``query'', can be used to direct attention toward specific regions of a scene, effectively building a predictive, content-addressable map from a single view. We further propose representing a scene not as a dense grid of descriptors, but as a sparse set of view vectors: the [CLS] tokens of the views visited by successive saccades. This view set is cheap to store, requiring only a handful of vectors per scene, which makes it a natural candidate both for embedded systems operating under tight memory constraints and for the compressed encoding of past saccades presumably maintained by biological visual systems.
\end{abstract}

\section{Introduction}

In the field of artificial vision, numerous studies have sought to  map the successive layers of artificial vision models onto the processing stages of the primate visual pathway, from the retina to the cortex~\cite{hubel1962receptive,felleman1991distributed,fukushima1980neocognitron,yamins2014performance,yamins2016using}. They revealed genuine convergences, from the elementary processing of oriented filters to the more global integration of the objects contained in the scene~\cite{zeiler2014visualizing,guclu2015deep,cichy2016comparison,eickenberg2017seeing,khaligh2014deep,schrimpf2020integrative}. These results may, however, remain superficial similarities~\cite{geirhos2019imagenet,bowers2023deep}, and cannot explain the unified percept produced by interpreting and understanding the spatial organization of a scene viewed through a sequence of saccades~\cite{melcher2008transsaccadic}. 

Looking at the image processing literature on one hand and the neuroscience literature on the other, one may rather consider a \emph{divergence} of representations than a convergence once the visuo-motor system is taken into account.
Indeed, classic image processing operates on complete scenes made up of regular pixel grids (images or videos), and the pixel data is processed in parallel at the patch level, either through progressive pooling (CNNs~\cite{lecun1998gradient,krizhevsky2012imagenet}) or through tokens (ViTs~\cite{dosovitskiy2021image}). This is very far from human visual processing, which relies on an inhomogeneous retina made of a central fovea of very high resolution and peripheral regions of low resolution~\cite{curcio1990human}. Human visual processing is also sequential: the eye performs saccades, sampling specific areas of the scene~\cite{yarbus1967eye,findlay2003active}. Since the two visual systems differ, one may expect their representation of space, or \emph{spatial information}\footnote{That is, the representation of the relative or absolute position of scene elements.}, to differ also. In artificial models, \emph{spatial relations}\footnote{That is, the relative positions between scene elements or between views, from which their Euclidean distance can be computed.} are derived from dense and absolute grid representations, such as those obtained at the output of a DINO or ViT model~\cite{caron2021emerging,oquab2024dinov2}. This grid  organization essentially preserves the geometry of the original image. By contrast, a primate visual system has no reference grid: views are produced by saccades, and the position of scene elements must be inferred from the eye's own motor commands (corollary discharge)~\cite{duhamel1992updating,sommer2002pathway,wurtz2008neuronal}, with gaze-related signals shaping spatial encoding in the parietal cortex~\citep{andersen1985encoding,crapse2008corollary}. Motor preparation may even help predict upcoming visual content~\citep{sommer2006influence}.

This divergence partly explains why artificial vision models, which excel at identifying object \emph{labels} from shape and texture statistics~\cite{geirhos2019imagenet,baker2018deep}, struggle with the distances, positions and relative sizes of the objects that compose the scene~\cite{kamath2023whatsup,tong2024eyes}. The problem of spatial modeling was thus addressed in multiple ways, which can be grouped into three families: (1) through the use of grid-structured dense descriptors, (2) through \emph{equivariant} descriptors incorporating geometric features, or (3) by incorporating a space of transformations. 
First, the dense grid descriptors mentioned above (such as DINO-v2) have been shown to yield strong performance in estimating local spatial attributes (such as depth) \citep{oquab2024dinov2}, and was extended to multi-view architectures that directly infer 3D geometric properties, including camera poses, point maps, and point tracks, across multiple viewpoints \citep{wang2025vggt}. 
Capsule networks and group-equivariant architectures were notable examples of the second approach, explicitly framing the problem as one of inverse graphics or architectural equivariance~\citep{hinton2011transforming,sabour2017dynamic,kulkarni2015deep,cohen2016group}. More recent self-supervised learning (SSL) methods tackle this challenge by imposing explicit geometric structure directly on the embedding space, such as forcing input transformations and spatial displacements to correspond to rotations on a hyperspherical latent space~\citep{gupta2024structuring}.
The third family of models structures the embedding space via forward models trained to predict future views conditioned on the current view and a transformation.~\cite{dangovski2022equivariant,garrido2023sie}. Such ``world models'' are trained on video data, operating within the embedding space itself, with strong regularization constraints to prevent representation collapse~\cite{ha2018world,lecun2022path,assran2023ijepa,bardes2024vjepa,balestriero2025lejepa}. 

How such a saccade-based system represents space remains an open question~\citep{bajcsy1988active,ballard1991animate}, and foveated, glimpse-based models have only started to explore this regime~\cite{mnih2014recurrent,cheung2016emergence,dauce2018active,dauce2020dual,jeremie2026foveated,ghaemi2026seq,immonen2026action}. Here, we ask how spatial relations can emerge from eye movements and visual predictions alone, using a simple predictive framework that combines a forward predictor and an inverse model operating in the representation space. Our approach rests on three main intuitions: (1) we exploit the spatial decorrelation property of foveal vision to learn structured equivariant representations in transformers, encouraging distinct views to yield distinct embeddings; (2) following \cite{jayaraman2015learning,agrawal2015learning}, we employ an inverse model, predicting eye displacement from pairs of view embeddings, to constrain the self-supervised representations to retain the spatial relations between views; and (3) we move away from grids of dense patch-embedding descriptors as a scene representation: each view is processed by the transformer as a full grid of patch tokens, but only its [CLS] token, which condenses the content of the view, is retained. A scene is then described by the set of [CLS] tokens of the views visited by successive saccades, a \emph{view set}. Since a few such tokens suffice to describe a scene, we call this representation sparse: the patch grids are discarded after encoding, and the scene is stored as a handful of vectors rather than as a dense grid of descriptors.

\section{Methods}
The model we propose is deliberately simple, yet sufficiently expressive to address our question.
It builds on a DINO-v1-pretrained visual transformer~\cite{caron2021emerging}, fine-tuned within a student--teacher predictive scheme with a slowly updated (EMA) teacher~\cite{grill2020bootstrap}, where a predictor conditioned on the motor command anticipates the representation of the next view in embedding space, and where an inverse model, recovering the action from a pair of representations, forces these representations to retain the spatial relation between views~\cite{agrawal2015learning,pathak2017curiosity}, while a strong consistency term with the teacher preserves their semantic content.

\subsection{Foveated views}\label{sec:views}
\begin{figure}[t]
  \centering
  \includegraphics[width=\linewidth]{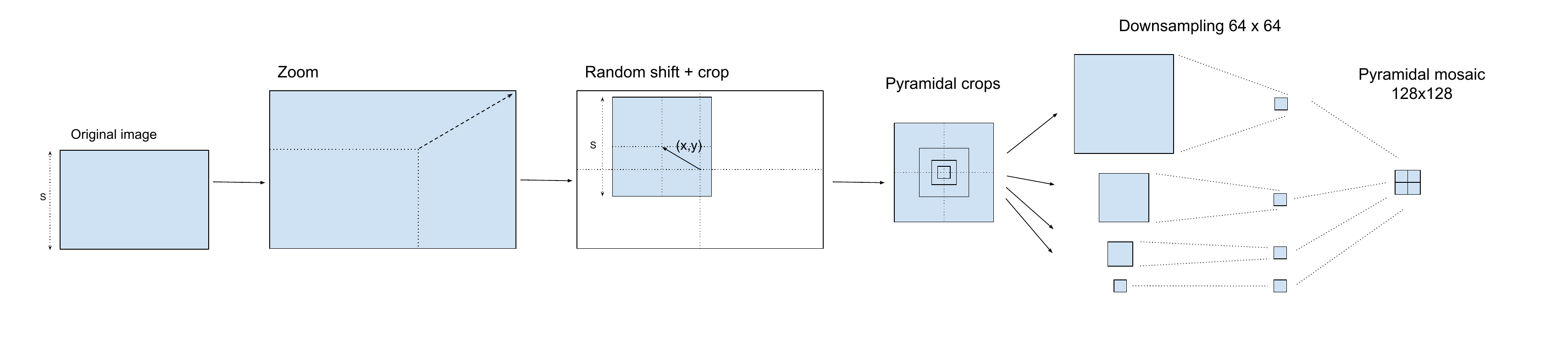}
  \caption{\textbf{Generation of foveated input views.} From left to right: the image is zoomed in, a view of size $S\times S$ is cropped around a randomly shifted center $(x,y)$, and four nested crops centered on that view are downsampled to $64\times64$ and assembled into a $128\times128$ pyramidal mosaic (sharp center, blurred periphery). Details in Section~\ref{sec:views}.}
  \label{fig:foveated-views}
\end{figure}

At the core of the system are two views, $\boldsymbol{x}_1$ and $\boldsymbol{x}_2$, of the same scene (see Figure~\ref{fig:shift-comparison}, left panel). These are foveal views, with only low spatial frequencies in the periphery (see Figures~\ref{fig:foveated-views} and~\ref{fig:attn-comparison}). 

\paragraph{Shifted views.}
Each input view is a partial view of the image, randomly shifted away from its center (Figure~\ref{fig:foveated-views}, ``Zoom'' and ``Random shift + crop'' stages). An image of size $H\times W$ is first zoomed to $H_z\times W_z$ pixels by bicubic interpolation. A position $(x,y)$ is then drawn from a 2D Gaussian distribution with standard deviation $\sigma$, and clipped to $[-1,1]$ (normalized coordinates: a unit shift moves the center by $S_z/2$). With a reference size $S=\min(H,W)$ and a zoomed size $S_z=\min(H_z,W_z)$, the center of the view is shifted from the center of the zoomed image, $(W_z/2, H_z/2)$, to $\boldsymbol{c} = (c_x, c_y) = \big((W_z + S_z x)/2,\, (H_z + S_z y)/2\big)$. The view is the $S\times S$ square centered on $\boldsymbol{c}$, i.e. the zoomed image cropped between $c_x \pm S/2$ horizontally and $c_y \pm S/2$ vertically, with mirror padding.

\paragraph{Foveal transformation.}
Foveal vision around the center of the view is then simulated by a pyramidal transformation with four resolution levels~\cite{geisler1998real} (Figure~\ref{fig:foveated-views}, ``Pyramidal crops'' to ``Pyramidal mosaic''). For $k\in\{1,2,4,8\}$, the crop $[c_x \pm S/(2k)] \times [c_y \pm S/(2k)]$ is resized to $64\times64$ pixels by bicubic interpolation, and the four images are concatenated into a $128\times128$ mosaic. The input thus carries high-resolution information at the center (the smallest crop), low-resolution information in the periphery (the whole view downsampled to $64\times64$), and two intermediate levels.

\subsection{Architecture}\label{sec:architecture}

We essentially consider the [CLS] token output vector of a DINO-type architecture~\cite{caron2021emerging}, which concentrates the description of a view\footnote{The patch tokens of a vision transformer do carry spatial information, but only as absolute positions on the grid of a single view, given by their positional embeddings; that the [CLS] token discards these grid positions is expected, and even desirable for a global description of the scene when multiple views are involved.}. Designed to be as rich as possible in invariant semantic content, the [CLS] token is not meant to retain relational information, from which the relative position of two views can be inferred. Encoding this information in it is the very principle of the learning scheme proposed here. The two views before and after a saccade (initial and final) are modelled by the 2D shift of the ``eye'', which is measured as the vector $(a_x,a_y)$, and which can more generically be regarded as a motor command $\boldsymbol{a}$ (or as eye ego-motion). The spatial ``relation'' between the two views is thus $\boldsymbol{a}$, and conversely a pair of views should in principle allow one to recover the command that produced them~\cite{wolpert1998multiple,agrawal2015learning}, unless the scene content leaves the displacement ambiguous. In an SSL context, we are interested in the induced latent representations. Let $\boldsymbol{z}_1$ and $\boldsymbol{z}_2$ be the representations of $\boldsymbol{x}_1$ and $\boldsymbol{x}_2$. 
Space, understood as a relation between views, then amounts to the existence of latent representations $\boldsymbol{z}_1$ and $\boldsymbol{z}_2$ rich enough for the action $\boldsymbol{a}$ to be recovered by the inverse model.

\begin{figure*}[t]
  \centering
  \begin{minipage}[c]{0.59\linewidth}
    \centering
    \textbf{(A)}\\[2pt]
    \includegraphics[width=\linewidth]{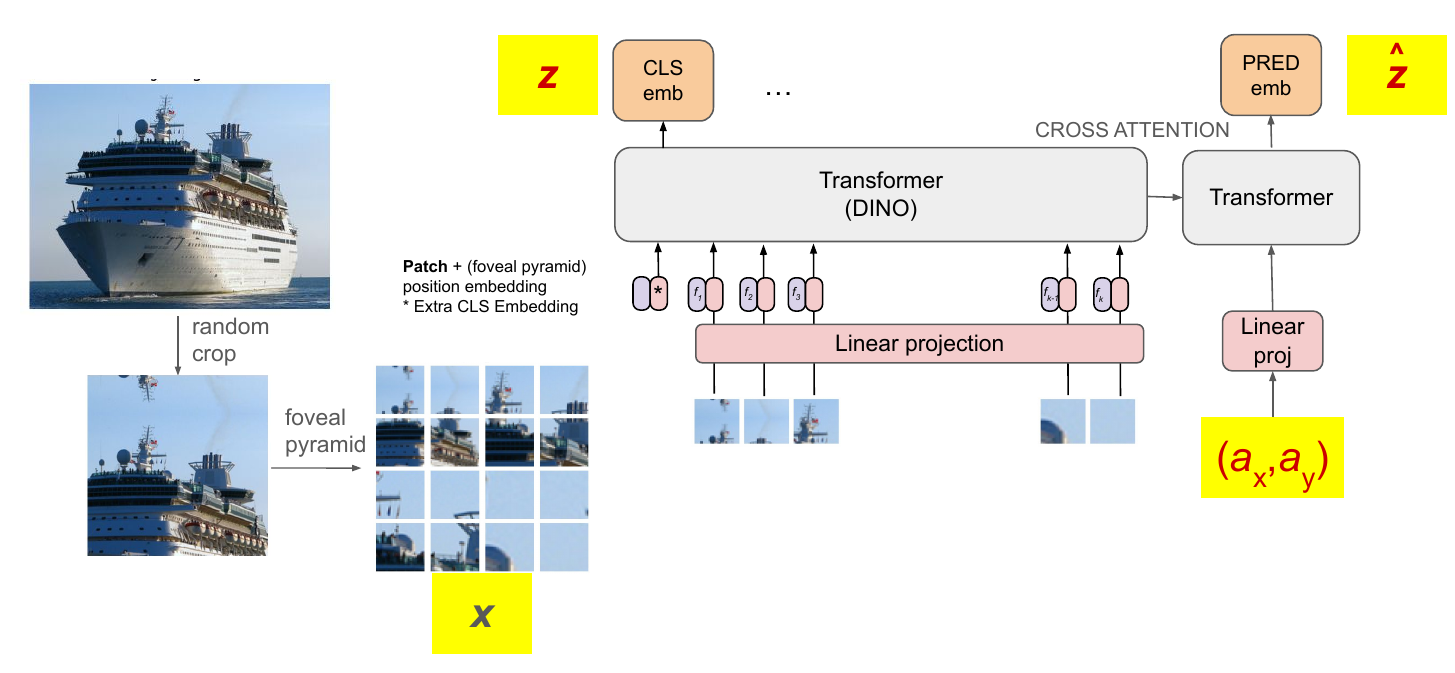}
  \end{minipage}\hfill
  \begin{minipage}[c]{0.39\linewidth}
    \centering
    \textbf{(B)}\\[2pt]
    \includegraphics[width=\linewidth]{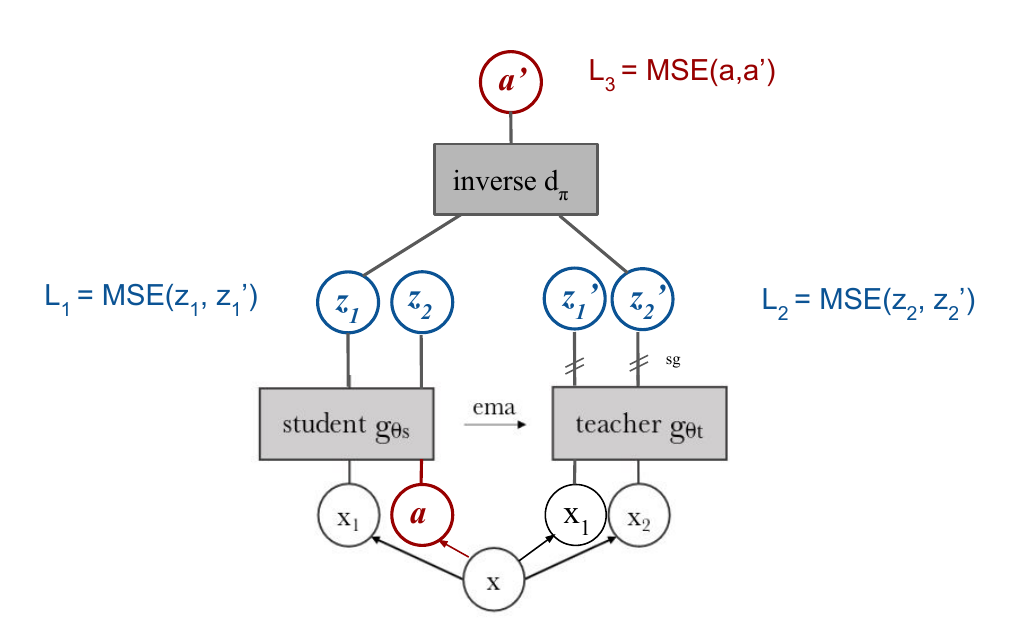}
  \end{minipage}
  \caption{\textbf{Predictive model and training pipeline.}
  \textbf{(A)}~Predictive model: the foveal view $\boldsymbol{x}$ is encoded by a pretrained DINO transformer, whose [CLS] output is the view representation $\boldsymbol{z}$; a predictor, conditioned on the displacement $(a_x,a_y)$ and cross-attending to the visual tokens, outputs the predicted representation [PRED] of the next view.
  \textbf{(B)}~Student--teacher training on triplets $(\boldsymbol{x}_1,\boldsymbol{x}_2,\boldsymbol{a})$, with the three losses $L_1$, $L_2$, $L_3$; the inverse model $d_\pi$ (top) recovers the displacement from a pair of representations. Details in Sections~\ref{sec:architecture} and~\ref{sec:training}.}
  \label{fig:model-training}
\end{figure*}

The encoder is a DINO~v1 vision transformer~\cite{caron2021emerging} (\texttt{vit\_base\_patch8\_224.dino}: $12$ blocks, token dimension $768$), shown in Figure~\ref{fig:model-training}A. The $128\times128$ foveal view $\boldsymbol{x}$ is split into $8\times8$ patches, which are flattened and linearly projected, giving $16\times16$ patch tokens plus the [CLS] token. Since the patches of the mosaic do not lie on a regular grid of the scene, their positional embedding is obtained by linearly combining DINO's positional encodings at the positions of the patches \emph{within} the foveal pyramid.

\paragraph{Forward model.}
The predictor is at the core of the system (Figure~\ref{fig:model-training}A, right). It is a cross-attention layer running in parallel to the encoder~\cite{dosovitskiy2021image,jaegle2021perceiver}: it takes as input a token obtained by a linear projection of $(a_x,a_y)$ to the embedding space, and attends to the visual tokens of the encoder. Its output token [PRED] is the predicted representation of the view reached after the displacement, denoted $\hat{\boldsymbol{z}}$ in panel~A and $\boldsymbol{z}_2$ in panel~B and in the following. The scheme remains self-supervised: the only training signal is the displacement, which the agent generates itself. The model thus performs a dual computation: encoding its own view $\boldsymbol{x}_1 \rightarrow \boldsymbol{z}_1$ through the main transformer pathway and predicting the future representation $\boldsymbol{x}_1, \boldsymbol{a} \rightarrow \boldsymbol{z}_2$ through the predictor pathway, in the spirit of joint-embedding predictive architectures~\cite{assran2023ijepa,bardes2024vjepa}. Once trained, this component will make it possible to build a predictive map from the current view, using a simple grid of coordinates as input (see Section~\ref{sec:prediction-map}). 

\paragraph{Inverse model.}
The inverse model $d_\pi$ adds a complementary constraint: it reads a pair of representations and outputs the displacement between the two views, $\boldsymbol{a}' = d_\pi(\boldsymbol{z}_1, \boldsymbol{z}_2')$ (Figure~\ref{fig:model-training}B, top), and thereby forces the representations to retain the spatial relation between views. An invariant encoding such as DINO's, which maps shifted views to nearly identical vectors (Figure~\ref{fig:shift-comparison}), cannot satisfy this constraint. Where forward-only schemes~\cite{ghaemi2026seq,thorat2025predicting} make the next representation \emph{predictable} from the action, the inverse model makes the action \emph{recoverable} from the representations. Here, the structure of the learning scheme imposes an equivariance property on the representation: the representation vectors change monotonically with the transformations applied to the input, in accordance with the definition of~\cite{cohen2016group,dangovski2022equivariant,garrido2023sie}. It also acts as a secondary safeguard against collapse, since a constant representation cannot predict a displacement that changes from one pair to the next. It is a $3$-layer MLP (hidden widths $512$ and $256$, ReLU activations).

\subsection{Training}\label{sec:training}
Training follows the student--teacher scheme of~\cite{grill2020bootstrap,caron2021emerging} (Figure~\ref{fig:model-training}B). A training example is a triplet $(\boldsymbol{x}_1, \boldsymbol{x}_2, \boldsymbol{a})$, where $\boldsymbol{x}_1$ and $\boldsymbol{x}_2$ are two foveal views of the same image (Section~\ref{sec:views}) and $\boldsymbol{a}$ is the eye displacement between them. During fine-tuning, the first view is centered on the image, so that $\boldsymbol{a}$ is the position of the second view; the shift predictors of Section~\ref{sec:representation} are instead trained and evaluated with both views randomly shifted, a stricter test of the spatial relation between views. The student $g_{\theta_s}$ encodes $\boldsymbol{x}_1$ into $\boldsymbol{z}_1$ and predicts $\boldsymbol{z}_2$ from $\boldsymbol{x}_1$ and $\boldsymbol{a}$; the teacher $g_{\theta_t}$ encodes $\boldsymbol{x}_1$ and $\boldsymbol{x}_2$ into $\boldsymbol{z}_1'$ and $\boldsymbol{z}_2'$; the inverse model predicts the displacement $\boldsymbol{a}' = d_\pi(\boldsymbol{z}_1, \boldsymbol{z}_2')$. The loss is the plain sum $L = L_1 + L_2 + L_3$ of three mean squared errors: $L_1 = \mathrm{MSE}(\boldsymbol{z}_1, \boldsymbol{z}_1')$, computed on \emph{unnormalized} representations, keeps the student consistent with the slowly updated teacher, which preserves the semantic content of the pretrained representations and prevents collapse; $L_2 = \mathrm{MSE}(\boldsymbol{z}_2, \boldsymbol{z}_2')$ trains the predictor; $L_3 = \mathrm{MSE}(\boldsymbol{a}, \boldsymbol{a}')$ forces the representations to retain the spatial relation between the views, and adds a secondary safeguard against collapse. The inverse model receives the teacher's $\boldsymbol{z}_2'$ rather than the prediction $\boldsymbol{z}_2$: since the predictor is given $\boldsymbol{a}$ as input, its output could otherwise pass the displacement directly to the inverse model (an information leak), without the visual representation having to encode it. Only the student is trained (stop-gradient on the teacher), so the gradient of $L_3$ reaches the DINO weights through $\boldsymbol{z}_1$. The teacher weights are an exponential moving average of the student weights, with a slow momentum of $0.9999$ to preserve the expressivity of the pretrained DINO representations.

Since the three losses are summed without weighting, the balance between objectives is set instead by learning rates that differ across the parts of the architecture: $\alpha_\text{backbone}=10^{-6} < \alpha_\text{predictor}=10^{-5} < \alpha_\text{inverse}=10^{-4}$. The pretrained backbone thus changes slowly, which preserves its content, while the predictor and the inverse model adapt faster to the current representations; together with $L_1$, this separation of time scales prevents representation collapse. We train on ImageNet-1k~\cite{russakovsky2015imagenet} for $20$ epochs, with batches of $64$ images, the AdamW optimizer~\cite{loshchilov2019decoupled}, bfloat16 autocast and gradient-norm clipping. The views are generated with a zoom factor of $1.5$, and a curriculum~\cite{bengio2009curriculum} progressively increases the shift between views: the standard deviation $\sigma$ of Section~\ref{sec:views} grows linearly from $0.07$ to $0.33$.

\paragraph{Masked levels.}
During fine-tuning, the first view $\boldsymbol{x}_1$ is further degraded at random, as a form of data augmentation: a level $\ell$ is drawn uniformly in $\{0,1,2,3\}$, and the $3-\ell$ outermost levels of the pyramid (Section~\ref{sec:views}) are set to zero, so that $\ell=3$ leaves the mosaic intact and $\ell=0$ keeps only the fovea (the $S/8$ crop). The target view $\boldsymbol{x}_2$ is always complete, so that the predictor must infer the representation of a complete view from a partial one. All probes (Section~\ref{sec:representation}) and all evaluations use complete views.

\paragraph{Uniform control.}
To separate the effect of foveation from that of fine-tuning, the same model is fine-tuned on uniform views, with the same procedure and hyperparameters: the shifted $S\times S$ view is simply downsampled to $128\times128$ pixels, and DINO's positional encodings are interpolated on the corresponding regular $16\times16$ grid. The masking of the first view is replaced by its uniform counterpart: only a central square is kept, of side $0.5$, $0.71$, $0.87$ or $1$ times the view width (a quarter, half, three quarters or all of its area), and the rest is set to zero.

\section{Results}

\subsection{Attention maps}
\begin{figure}[t]
  \centering
  \includegraphics[width=0.7\linewidth]{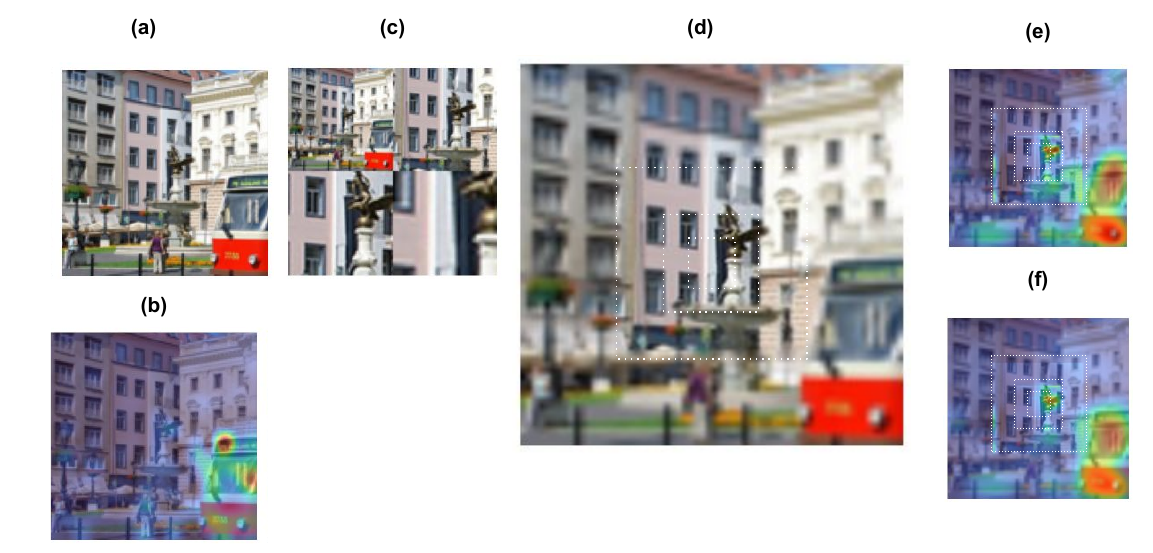}
  \caption{\textbf{Comparison of attention maps}. Different inputs, taken from a same photograph, are considered. Panel (a) : a crop of the original scene, downsampled to $128\times128$ pixels, is sent to the model. Panel (b) overlays the average attention map of the CLS token at the last block. Panel (c): the same image zone is transformed according to the pyramidal/foveal approach, i.e., built from four nested sub-images. Panel (d) shows the reconstruction, in standard Cartesian space, of the visual information content (i.e. sharp at the center, blurred in the periphery). The reconstructed attention map of the last block is shown before fine-tuning (panel (e)), and after fine-tuning (panel (f)).}
  \label{fig:attn-comparison}
\end{figure}

It is important to understand the effect of the foveal deformation on the internal representations of the transformer. The foveal mosaics (Figure~\ref{fig:foveated-views}), of size $128 \times 128$ pixels, are more ``compressed'', and have a different spatial organization than the images that were used during the initial training of DINO~\cite{caron2021emerging}. The positional encodings were therefore reconstructed by interpolation~\cite{dosovitskiy2021image}. As an illustration, Figure~\ref{fig:attn-comparison} compares the average attention maps at token [CLS] in the last block of the transformer, before and after fine-tuning, on foveal inputs and on a standard input (city scene). Those maps appear consistent across the two visual interface geometries (uniform and foveal). Similar regions (e.g. bus and central pedestal) attract the majority of spatial attention, regardless of whether the visual input is plain or foveal. Interestingly, peripheral regions (pedestrians, bollards) attract part of the spatial attention for the standard input, whereas these same regions remain essentially blurred and indistinct for the foveal ones.

\subsection{Representation analysis}\label{sec:representation}
\begin{figure}[t]
  \centering
  \includegraphics[width=\linewidth]{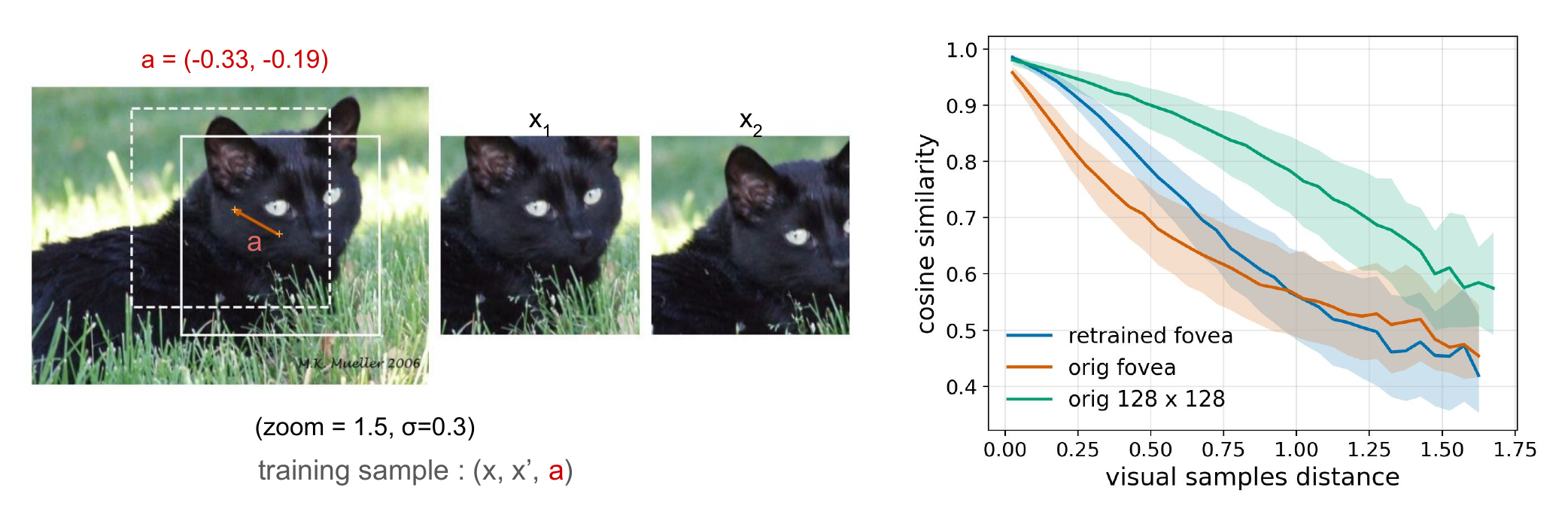}
  \caption{\textbf{Similarity between shifted views.} Left: two views $\boldsymbol{x}_1$ and $\boldsymbol{x}_2$ of the same scene, and their displacement $\boldsymbol{a}=(a_x,a_y)$ in normalized coordinates (Section~\ref{sec:views}). Right: cosine similarity between the [CLS] representations of two views, as a function of the normalized distance between them, averaged over random shifts on the ImageNet-1K validation set, for DINO with uniform $128\times128$ inputs (green), DINO with foveal inputs (orange), and the fine-tuned foveal model (blue).}
  \label{fig:shift-comparison}
\end{figure}

Let us now consider the feature vectors read at the output of the [CLS] token pathway, and compare their spatial diversity across visual interface geometries. The right panel of Figure~\ref{fig:shift-comparison} gives an intuition of this diversity by measuring the cosine similarity between two spatially-shifted representations extracted from the same image (the lower the cosine similarity, the higher the spatial diversity). The standard visual inputs (resized to $128\times128$) are compared with the foveal ones, before and after fine-tuning. As expected, the similarity between representations decreases with the spatial distance between them, but this decrease is much steeper for foveal inputs. A persistence of cosine similarity at large distances reflects a form of spatial \emph{invariance}, a property that is encouraged in DINO's setup. By altering the underlying geometry, our foveal input sharply reduces this spatial invariance, providing fertile ground for equivariant representations. After fine-tuning, we observe however a slight reversal of this trend, with a somewhat slower decay. What fine-tuning adds to the representations, and allows the displacement to be decoded, is not known at this stage. A plausible account is that estimating the displacement between two views requires features of one view to be matched with features of the other; such a matching must rely on features shared by the two views, added during training, which would slightly raise the similarity between distant views.
\begin{table}[t]
  \centering
  \caption{\textbf{Probes on the frozen [CLS] representations} (ImageNet-1K validation set). Top-1: linear head; MSE: displacement between two randomly shifted views ($2\sigma^2\approx0.22$ for a constant guess). DINO on the full $224\times224$ image: $78.4\%$.}
  \label{tab:probes}
  \begin{tabular}{lcccc}
    \toprule
    & \multicolumn{2}{c}{Uniform views} & \multicolumn{2}{c}{Foveal views} \\
    \cmidrule(lr){2-3}\cmidrule(lr){4-5}
    & DINO & fine-tuned & DINO & fine-tuned \\
    \midrule
    Top-1 accuracy (\%) $\uparrow$ & $73.5$ & $70.1$ & $62.8$ & $65.1$ \\
    Displacement MSE $\downarrow$ & $0.127$ & $0.043$ & $0.146$ & $0.039$ \\
    \bottomrule
  \end{tabular}
\end{table}

Another way to compare the expressiveness of the output representations is to train probes on specific tasks, with all weights frozen: (1) a linear head on ImageNet labels, and (2) an MLP that takes the two representations $\boldsymbol{z}_1$ and $\boldsymbol{z}_2$ of two randomly shifted views and predicts the displacement between them. The two factors of interest, foveation and fine-tuning, are crossed in a $2\times2$ design (Table~\ref{tab:probes}). The linear heads are trained for $20$ epochs (SGD, momentum $0.9$, $5$-epoch linear warmup then cosine annealing); the displacement probes for $100$ epochs (AdamW, $16$-epoch warmup then cosine annealing). 

\emph{Classification.} Three factors change the accuracy. The crop alone (a $128\times128$ view containing 30 to 50\% of the original pixels) costs $4.9$ points with respect to DINO on the full image ($78.4\%\to73.5\%$). Foveation costs a further $10.7$ points with the DINO weights ($73.5\%\to62.8\%$). Fine-tuning, which uses no label, has opposite effects on the two inputs: it costs $3.4$ points on uniform views ($73.5\%\to70.1\%$), but recovers $2.3$ points on foveal views ($62.8\%\to65.1\%$), halving the cost of foveation ($10.7\to5.0$ points). A plausible reading is that on foveal views, fine-tuning mostly adapts the pretrained encoder to an input it was not trained on, whereas on uniform views only the cost of the spatial objective remains.

\emph{Displacement.} The picture is reversed. With the DINO weights, the displacement is poorly decoded from either input (MSE $0.127$ for uniform views, $0.146$ for foveal views, against $2\sigma^2\approx0.22$ for a constant guess), and foveation by itself does not help, although foveal descriptors are far less similar to each other (Fig.~\ref{fig:shift-comparison}): dissimilar does not mean informative. Fine-tuning is the main factor: it reduces the error by $66\%$ on uniform views ($0.127\to0.043$) and by $74\%$ on foveal views ($0.146\to0.039$). This gain is due to the inverse objective: fine-tuned without it, the foveal model decodes the displacement hardly better than DINO ($0.138$), with a similar accuracy ($64.8\%$; Appendix~\ref{app:ablation}). Foveation brings a smaller, consistent gain once the model is fine-tuned ($-10\%$), in line with the inverse model used during training ($0.0150$ vs.\ $0.0172$, Appendix~\ref{app:forward}). The relational information between views is thus brought by the self-supervised fine-tuning, whatever the input; foveation adds a modest advantage on displacement, at the cost of $5$ points of classification. The forward model, used for the prediction maps below, is evaluated in Appendix~\ref{app:forward}: it halves the error of a predictor that ignores the displacement, with foveal and uniform inputs alike.

\subsection{Spatial Prediction maps}\label{sec:prediction-map}

\begin{figure}[t]
  \centering
  \includegraphics[width=\linewidth]{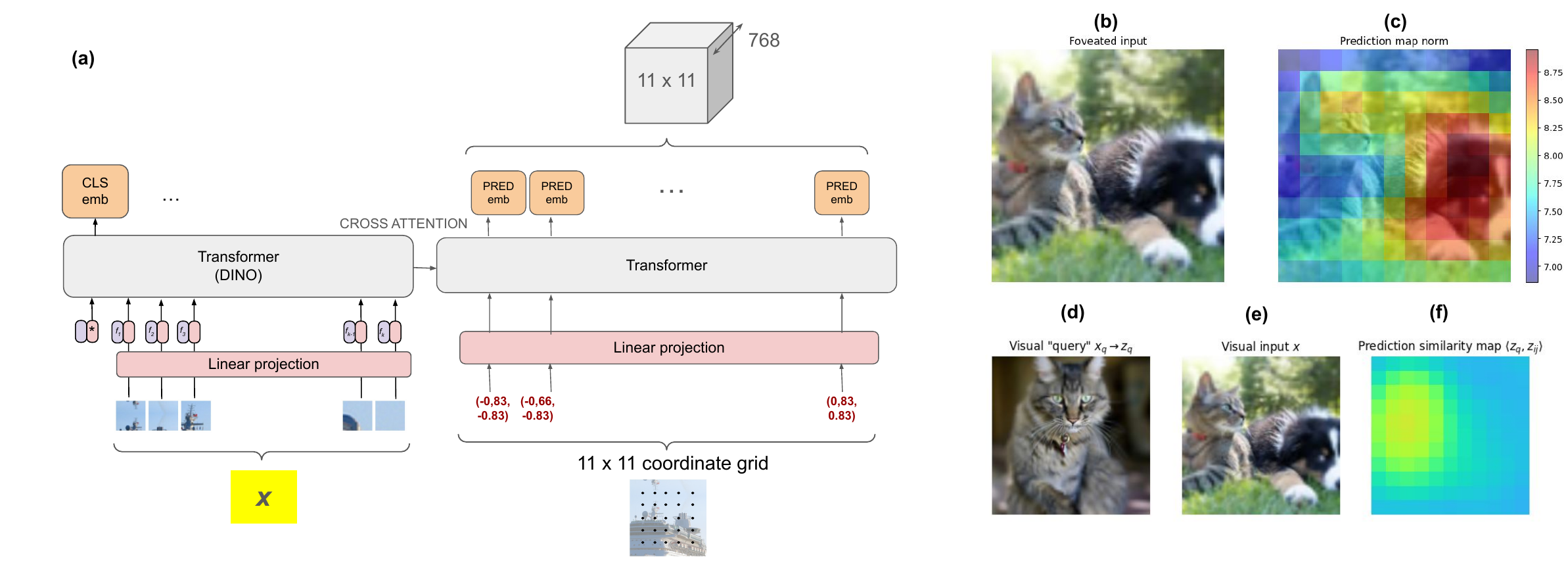}
  \caption{\textbf{Spatial prediction map}. \textbf{(a)} a spatial prediction map is obtained by parallelizing the predictor's output over a set of coordinates arranged on a regular grid, producing, from a single foveal input, an output tensor of size $11\times11\times768$. \textbf{(b)} example of a foveal image. \textbf{(c)} overlay representation of the norm of the $11\times11$ prediction vectors, color-coded to form a ``saliency'' map. \textbf{(d)} a ``query'' foveal view with a cat at the center of the image. \textbf{(e)} visual input. \textbf{(f)} map of the \emph{cosine similarity} between the query $z_q$ and the prediction grid of vectors $z_{ij}$'s.}
  \label{fig:prediction-map}
\end{figure}

The trained model has a forward model capable of predicting a ``future'' feature vector $z'$ from a current view $x$ and a displacement $a$. The transformer architecture makes it straightforward to parallelize this principle to produce multiple predictions from a single view. If we thus define a ``map'' made of a regular grid of eye displacement, relative to the central view, we obtain a prediction extended over the Cartesian space, derived from a single foveal input (see Figure~\ref{fig:prediction-map}). This results in a feature map of size $11\times11\times768$. This map allows testing whether the model can interpret the spatial content of the scene from the central view, at different grid  coordinates.

\emph{Norm of the predictions.} The norm of the predicted vectors varies across the map, and, interestingly, appears higher where the targeted region has a more readily interpretable content: in Figure~\ref{fig:prediction-map}c, over the most characteristic parts of the two animals, the muzzle and the eyes. 
A possible account lies in the regression objective: since the predictor is trained with a mean squared error on unnormalized representations, its output approximates the average of the representations compatible with the current view, and this average has a smaller norm when these representations are more diverse, that is, when the content of the targeted region is more uncertain. The norm would then act as a confidence of the prediction, in line with the links between embedding norm and uncertainty reported elsewhere~\cite{shi2019probabilistic,draganov2025embeddingnorms}; this remains a hypothesis that calls for further investigation.

\emph{Correspondence with a reference view.} To probe what is predicted in each region beyond the norm, we compare the predicted vectors with the encoding of a reference image, here a view centered on a cat, taken from another image. The cosine similarity between this reference vector and the predicted vectors is higher in the region of the cat than elsewhere (Figure~\ref{fig:prediction-map}f): the predictions targeted at this region carry content that corresponds to the encoding of a cat, although this region is seen only at low resolution from the central view. %

\subsection{View set}

Naturally, a key expected feature of an architecture built around foveal vision is the ability to integrate multiple views of the same visual scene in order to extract holistic, scene-level features. This multi-view integration problem is a classical one, which has been addressed in many different ways~\cite{mnih2014recurrent,cheung2016emergence,dauce2018active,thorat2025predicting,ghaemi2026seq}.

From the standpoint of a natural or artificial vision system, it is important to distinguish the current view, currently being processed by the visual system, from past views, which can be assumed to have been stored in a lightweight or compressed form. 
We consider the scene as encoded in a \emph{set} of views $\{\boldsymbol{z}_1, \boldsymbol{z}_2, \dots, \boldsymbol{z}_k\}$ with \emph{no} explicit spatial indication, assuming the spatial relations between any pair $(\boldsymbol{z}_i, \boldsymbol{z}_j)$ to be computable on demand by the inverse model. 
The order of the views is thus considered irrelevant, consistent with a set-based structure~\cite{lee2019set}. Only one [CLS] vector is stored per view: $k$ tokens for $k$ saccades ($k\le15$ here), against $256$ patch tokens for a single $128\times128$ view, or $784$ for DINO on a $224\times224$ image.

\emph{Procedure.} Each image is described by $30$ views at random positions ($\sigma=0.33$), encoded by the frozen model. The target $\boldsymbol{z}^*$ is the view, among them, to which the linear head of Section~\ref{sec:representation} gives the highest logit for the true label, i.e.\ the best fixation point to recognize the object. A two-block set transformer without positional encoding receives a random subset of $1$ to $14$ of these views, and predicts $\boldsymbol{z}^*$ through a cross-attention token, with a mean squared error ($100$ epochs, AdamW).

\begin{figure}[t]
  \centering
  \includegraphics[width=\linewidth]{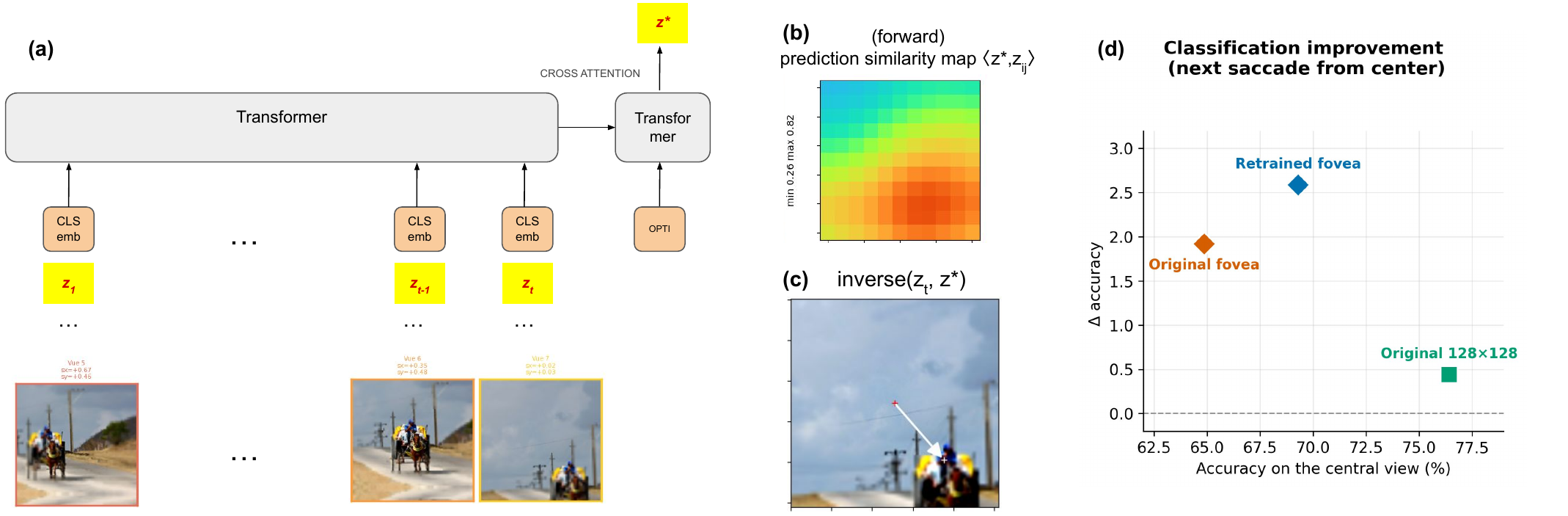}
  \caption{\textbf{Foveal view-set transformer.} \textbf{(a)} The encodings $\boldsymbol{z}_1, \dots, \boldsymbol{z}_t$ of past views are processed as a set of tokens; a cross-attention token outputs the target $\boldsymbol{z}^*$. \textbf{(b)} Similarity between $\boldsymbol{z}^*$ and the prediction map of the current view. \textbf{(c)} Displacement computed by the inverse model from $\boldsymbol{z}_t$ and $\boldsymbol{z}^*$. \textbf{(d)} Accuracy gain after the saccade, for DINO with uniform views (green), DINO with foveal views (orange), and the fine-tuned foveal model (blue).}
  \label{fig:set-transformer}
\end{figure}

The behaviour of our view-set transformer is then tested after training (Figure~\ref{fig:set-transformer}b--d). 
The predicted target $\boldsymbol{z}^*$ can be turned into a gaze displacement. %
The target $\boldsymbol{z}^*$ thus acts as a ``query'' that sets the goal of the next saccade, toward the main object of the scene. It can be compared with the prediction map of the current view, as in the previous section (Figure~\ref{fig:set-transformer}b). Alternately, a 2D vector displacement in the image referential can be computed from the \emph{inverse} model applied on a current representation $\boldsymbol{z}$ and target one $\boldsymbol{z}^*$ (Figure~\ref{fig:set-transformer}c). Noticeably, this inverse pathway doesn't require the heavy calculation of a prediction map and should be preferred in a resource-constrained context.

The validity of this displacement in the Cartesian space is difficult to evaluate in the absence of explicit coordinates
for the objects in the ImageNet dataset. We thus measure its effect on recognition: the central view is encoded as $\boldsymbol{z}_\text{center}$ and classified; the displacement probe gives $\boldsymbol{a}^* = d(\boldsymbol{z}_\text{center}, \boldsymbol{z}^*)$; the view reached at $\boldsymbol{a}^*$ is encoded and classified, and its accuracy is compared with that of the central view, without any label information. This comparison was made on Imagenet validation set, by training three ``lightweight'' 2-blocks set transformers on different sets of vectors serving as input tokens, coming either from plain or foveal cropped views, and being first transformed either with the original DINO weights or with our finetuned model (Figure~\ref{fig:set-transformer}d). The gain of accuracy appears significant for both models including a foveal transformation, but negligible for the one with standard inputs, reflecting once again the absence of usable spatial information in the original DINO [CLS] representations. Interestingly, the foveal transformation alone already yields a surprisingly high gain of +2\%, closely approaching that of our fine-tuned model (+2.5\%). This indicates that, despite the inverse model's lower precision in predicting the shift (see Table~\ref{tab:probes}), some spatial information is yet present in the foveal representation vector, allowing heading in a direction that may improve recognition.

\section{Discussion}

\paragraph{Related work.}
This work belongs to a rapidly growing line of research on learning spatial representations through active exploration of the environment. We discuss below a handful of works that resonate most closely with ours, without claiming exhaustive coverage of this fast-moving area.\begin{itemize}
    \item seq-JEPA~\cite{ghaemi2026seq} conditions a transformer predictor on an action embedding to anticipate the next view's representation, and shows this drives the encoder toward equivariance while an aggregate token stays invariant. It differs from ours in relying on uniform-resolution salient patches rather than genuinely foveated inputs, and in deriving equivariance purely from the forward predictive loss, with no inverse model recovering the action.
    \item Thorat et al.~\cite{thorat2025predicting} train Glimpse Prediction Networks to forecast the next fixation's embedding from the saccadic displacement, and show the resulting representations align with human visual cortex. Their glimpses, however, are full-resolution crops rather than foveated views, their backbone is kept frozen rather than fine-tuned, and the displacement is used only as a forward signal, with no inverse model making space recoverable rather than merely predictable from the representations.
    \item Immonen~\cite{immonen2026action} builds a strikingly similar pipeline on a frozen DINOv2 backbone, with genuine foveation (lowpass-filtered periphery) and an action-conditioned belief transition predicting the next glimpse's token, and shows via ablation that removing action conditioning collapses transition-dependent tasks. Unlike ours, it keeps the backbone entirely frozen and includes no inverse model, casting space instead as belief transitions within a POMDP-style planning agent rather than as a property made recoverable through joint fine-tuning.
    
\end{itemize} 

\paragraph{Limitations.}
The study uses a single backbone (DINO ViT-B/8), a single dataset (ImageNet-1k), and gaze shifts restricted to 2D translations at a fixed zoom. The prediction maps are illustrated on examples; their quantification, by the localisation of known views and of annotated objects, and a test of the norm as a confidence measure are left for future work.

\paragraph{Summary.}
The objective of this paper was to highlight (1) the lack of spatial content in the feature vectors produced by standard self-supervised architectures, and (2) the central role of the inverse model, combined with a forward model, in leading latent representations to integrate spatial content. Two constraints weigh on the representation $\boldsymbol{z}$. The first is to preserve the content of the scene, as provided by the pretrained DINO encoding, which was originally learned under an invariance objective~\cite{caron2021emerging,chen2020simple}. 
The second, imposed by the inverse model, is that two shifted views differ enough for the displacement between them to be recovered.
They need thus to integrate features that can be matched from one view to the other, from which the displacement is estimated; the slightly higher similarity between distant views after fine-tuning (Figure~\ref{fig:shift-comparison}) is consistent with this requirement. 
Fine tuning therefore moves the model toward an equivariant description (Section~\ref{sec:architecture}), in the spirit of equivariant self-supervised approaches such as E-SSL~\cite{dangovski2022equivariant} and SIE~\cite{garrido2023sie}. Unlike SIE, which prevents collapse to invariance through a dedicated hypernetwork predictor, our mechanism relies on an inverse model recovering the action itself.
Invariant representations satisfy both the consistency and the forward objectives, since the next view then becomes trivially predictable, but not the inverse objective; accordingly, the displacement is decoded far more accurately after fine-tuning (Table~\ref{tab:probes}), and hardly better than with the DINO weights when the inverse objective is removed (Appendix~\ref{app:ablation}). Fine-tuning adds this spatial content while largely preserving label information: the displacement error drops by two thirds or more, while the top-1 accuracy changes by a few points (Table~\ref{tab:probes}). This holds for uniform and foveal views alike.

The proposed sparse view set, as opposed to dense, DINOv3-like scene descriptors, is motivated by biological plausibility. A system under strong energy constraints, such as the brain, may retain only the essential content of a scene, in an addressable and ``actionable'' form, for instance a motor displacement toward a target. The view set is such a compact description, with a few vectors per scene. It could suit embedded systems with limited memory, and it is consistent with the compressed trace of past saccades proposed for human vision~\cite{irwin1991information}.
In the view set, this content allows a target $\boldsymbol{z}^*$ to act as a query: combined with the current view by the inverse model, it induces a displacement $\boldsymbol{a}^*$ that improves recognition (Figure~\ref{fig:set-transformer}d). 
 
We have finally proposed a learning scheme for a latent space from which the relative position of views can be decoded. It remains a \emph{relative space} rather than an absolute one, since it depends entirely on the movement and displacement capabilities of the agent. 
Looking a bit further ahead, learning an \emph{action decoder} (inverse policy) could also support the acquisition of ``how-to-do'' knowledge, such as motor skills.

This raises the question of ``objects'', since there is no equivalence between a view and an object. With ImageNet labels only, the view-set experiment shows that a target view can be predicted from a few views that are not centered on the object, and turned into a saccade that improves recognition. Whether this target relates to the position of the object in space remains to be tested on datasets with annotated object positions, such as COCO~\cite{lin2014microsoft}.
Following the intuition of a dichotomy between \emph{objects} and \emph{space}, as observed in the ventral and dorsal visual pathways of the nervous system~\cite{ungerleider1982two,goodale1992separate}, one could also hypothesize a more explicit decomposition of the latent state: $z_t = (c_t, p_t)$, where $c_t$ would reflect the invariant content (the object) while $p_t$ would reflect the equivariant content (the pose).
Our results nonetheless suggest that a mixed position/label content can be read from a sparse set of representations, without a dense embedding as in DINOv2 or DINOv3~\cite{oquab2024dinov2,simeoni2025dinov3}. This content could also be adapted to a task by reinforcement learning~\cite{damasse2018reinforcement}.

Finally, comparing the representational geometry of our model, via RSA~\cite{kriegeskorte2008representational}, with primate LFP recordings during match-to-sample tasks~\cite{fuster1971neuron,miller1996neural} would test whether the spatial code found here has a biological counterpart.

\bibliographystyle{unsrt}
\bibliography{biblio}

\appendix
\section{Forward model evaluation}\label{app:forward}
We evaluate the fine-tuned models in a single pass over the ImageNet-1K validation set, with the first view centered and the second view shifted with the amplitude of the last training epoch (Table~\ref{tab:forward}). The forward model is compared with two controls: a no-motion baseline, which ignores the displacement and returns the representation of the current view, $\boldsymbol z_1'$, and the same predictor fed with the displacement of another image of the batch. For both foveal and uniform inputs, the forward model halves the error of the no-motion baseline, and a wrong displacement raises the error above this baseline: the prediction depends on the commanded displacement, not only on the current view. Foveation leaves the accuracy of the forward model unchanged; the displacement is recovered slightly more accurately by the inverse model from foveal representations.

\begin{table}[h]
  \centering
  \caption{Forward and inverse models after fine-tuning (MSE on the ImageNet-1K validation set, $50\,000$ images; standard errors $\leq 2.4\times10^{-4}$).}
  \label{tab:forward}
  \begin{tabular}{lcc}
    \toprule
    & Foveal & Uniform \\
    \midrule
    Forward, $\mathrm{MSE}(\boldsymbol z_2, \boldsymbol z_2')$ & $0.0222$ & $0.0220$ \\
    No-motion baseline, $\mathrm{MSE}(\boldsymbol z_1', \boldsymbol z_2')$ & $0.0434$ & $0.0424$ \\
    Forward, displacement of another image & $0.0498$ & $0.0516$ \\
    Inverse, $\mathrm{MSE}(\boldsymbol a, \boldsymbol a')$ & $0.0150$ & $0.0172$ \\
    \bottomrule
  \end{tabular}
\end{table}

\section{Ablation of the inverse objective}\label{app:ablation}
To isolate the contribution of the inverse objective, the foveal model is fine-tuned with the same procedure without $L_3$, i.e.\ with the consistency and forward losses only. Training remains stable: the consistency term alone prevents collapse. The two probes of Section~\ref{sec:representation} are then trained on the frozen representations (Table~\ref{tab:ablation}). For speed, they are trained on precomputed representations of complete views, $10$ per training image and $30$ per validation image, whereas the other models were probed on views drawn online. Without the inverse objective, fine-tuning still raises the accuracy ($+2.0$ points, against $+2.3$ with it), but leaves the displacement almost as poorly decoded as with the DINO weights ($0.138$, against $0.146$; $0.039$ with the full objective). The gain in accuracy thus comes from the adaptation of the encoder to foveal inputs, and the spatial content from the inverse objective.

\begin{table}[h]
  \centering
  \caption{Ablation of the inverse objective, foveal views (probes on the frozen [CLS] representations, ImageNet-1K validation set).}
  \label{tab:ablation}
  \begin{tabular}{lccc}
    \toprule
    & DINO & fine-tuned without $L_3$ & fine-tuned \\
    \midrule
    Top-1 accuracy (\%) $\uparrow$ & $62.8$ & $64.8$ & $65.1$ \\
    Displacement MSE $\downarrow$ & $0.146$ & $0.138$ & $0.039$ \\
    \bottomrule
  \end{tabular}
\end{table}

\end{document}